\documentclass[runningheads]{llncs}

\usepackage[T1]{fontenc}

\usepackage{graphicx}
\usepackage{amsmath, amssymb}
\usepackage{mathtools}
\usepackage{xcolor}
\usepackage[caption=false]{subfig}
\usepackage{multirow}
\usepackage{microtype}
\usepackage{siunitx}

\newcommand{\coopstrat}{CS}
\newcommand{\indivstrat}{IS}

\begin{document}

\title{Optimal Performance of Cooperative Energy-Replenishment in Robot Swarms}

\titlerunning{Cooperative Energy-Replenishment in Robot Swarms}

\author{
    Julian Rau\inst{1}\orcidID{0009-0006-0913-6555} \and
    Mohamed S. Talamali\inst{2}\orcidID{0000-0002-2071-4030} \and
    Genki Miyauchi\inst{3}\orcidID{0000-0002-3349-6765} \and
    Usama Ali\inst{1}\orcidID{0009-0004-2674-5681} \and
    Mengyao Liu\inst{4}\orcidID{0000-0003-1714-5022} \and
    Danny Hughes\inst{4}\orcidID{0000-0002-0750-3693} \and
    Thomas Watteyne\inst{5}\orcidID{0000-0002-3695-9315}\and
    Roderich Groß\inst{1,2}\orcidID{0000-0003-1826-1375}}
\authorrunning{J. Rau et al.}

\institute{
    Department of Computer Science, Technical University of Darmstadt, Germany 
    \email{\{julian.rau, usama.ali, roderich.gross\}@tu-darmstadt.de} \and
    School of Electrical and Electronic Engineering, The University of Sheffield, UK \email{m.s.talamali@sheffield.ac.uk} \and
    Bristol Robotics Laboratory, University of Bristol, Bristol, UK \email{g.miyauchi@bristol.ac.uk}\and
    DistriNet, KU Leuven, Leuven, Belgium \newline
    \email{\{mengyao.liu, danny.hughes\}@kuleuven.be}\and
    Inria, France \email{thomas.watteyne@inria.fr}
}
\maketitle              % typeset the header of the contribution
\begin{abstract}
For robot swarms to operate over extended time periods,
they need to coordinate when and how to replenish their energy.
To address this challenge, 
we present an analytical model of a cooperative energy-replenishment strategy in which some robots perform tasks while others periodically provide energy.
Given the mission parameters, the model optimally synchronizes the robots' cycles 
with respect to both throughput and energy efficiency of the swarm, which is challenging due to cyclic dependencies.
The model is validated through simulation, benchmarked against two numerical optimizers, and used to compare the cooperative strategy to an individual one that lets all robots work and replenish their own energy.
Finally, we analyze the impact of different energy storage technologies
on the swarm's performance.

\end{abstract}
\section{Introduction}
Many real-world applications benefit from large groups of robots that operate over extended periods of time. Examples include
    warehouse logistics~\cite{marques2022multi,schranz2020swarm}, agriculture~\cite{lytridis2021overview,pearson2022robotics},
    environmental monitoring~\cite{DuarteMonitoring}, and 
    post-disaster communication support~\cite{zobel2019}.
From this arises the need for strategies that determine how and when robots should replenish their energy, enabling long-term operation.

Providing a persistent power supply to swarm robots---for example, via tethered, inductive, or solar-based systems---is often impractical due to tether entanglement, lack of pre-existing infrastructure, or the intermittent nature of solar energy~\cite{robotics12040117tether,arvin2018perpetualinductive,en18051174solar}. In contrast, systems relying on periodic energy replenishment require robots to intermittently suspend mission activities to recharge at fixed stations~\cite{FouadAlternating,MCFARLAND1997179,EnergyAwareMultiGoalMotionPlanning,YuUAVrecharging}. In such scenarios, lower bounds on swarm size must be established to ensure operational continuity~\cite{drones_recharging}, while upper bounds on throughput and efficiency can be modeled based on known mission parameters~\cite{Miyauchi}.

An alternative strategy for periodic energy replenishment involves energy transfer between members of the swarm~\cite{Miyauchi}. This process, referred to as ``trophallaxis'', is inspired by the biological exchange of fluids observed in certain ant and honeybee species~\cite{meurville2021trophallaxisAnts,camazine1998proteintrophallaxisBees}. While early robotics research explored these cooperative behaviors primarily through simulations and probabilistic frameworks~\cite{kubo2004robottrophallaxis,melhuish2007collectivetrophallaxis,schioler2008trophallaxis}, recent work has shifted toward modeling dynamic resource allocation. These include patrolling drones serviced by mobile ground stations to ensure operational uptime~\cite{porcelli2025contextbatteryswapping,diller2025hitchhiker,YuUAVrecharging}, with a focus on optimizing mission duration~\cite{diller2025hitchhiker,YuUAVrecharging} or maximizing energy efficiency~\cite{porcelli2025contextbatteryswapping}. Furthermore, hybrid replenishment architectures have been proposed to combine mobile chargers with fixed stations, often employing online auction-based mechanisms to coordinate energy distribution in real-time~\cite{huang2025mobipower,UAVchargingstrategies}.

Modeling cooperative energy-replenishing (trophallactic) strategies remains a challenge due to inherent cyclic dependencies between robots providing energy and those receiving it.
To the best of our knowledge, no analytical tools exist that can be used to predict system-level performance such as the swarm's throughput or energy efficiency.
Such tools would enable rapid evaluation of emerging  technologies, such as swarms of robots using supercapacitors as energy storage, promising per-robot duty cycles of up to $99\%$~\cite{liu2025capbot}.

This paper presents an analytical model for cooperative energy-replenishing in robot swarms\footnote{Preliminary findings were outlined in an extended abstract in \cite{RauExtendedAbstract}.}.
We assume that some members (workers) perform tasks while others (chargers) periodically replenish their energy to share with workers (trophallaxis).
The model synchronizes chargers and workers in a way that is optimal with respect to both the swarm's throughput and energy efficiency.
By supporting concurrent energy transfer---where a single charger services multiple workers simultaneously---the model accommodates high-capacity replenishment scenarios.
The model is validated through simulation and benchmarked against two numerical optimizers, demonstrating the superiority of the closed-form solution over both.
The performance of the cooperative strategy is compared against the individual (self-charging) strategy proposed in~\cite{Miyauchi} for a range of missions. 
Furthermore, the model facilitates a comparison of energy storage technologies, serving as a decision-support tool for system developers during the design phase.

%Structure of this paper
The remainder of this paper is organized as follows.
Section~\ref{sec:problem_formulation} defines the problem. In
Section~\ref{sec:derivation}, the analytical model is derived. Section~\ref{sec:validation} validates it through simulations and benchmarks it against two optimizers.
Section~\ref{sec:results} reports the results.
Section~\ref{sec:conclusion} concludes the paper.

\section{Replenishment Scenario and Strategies}
\label{sec:problem_formulation}

\begin{figure}[t]
    \centering
    \subfloat[Individual Strategy]{
        \includegraphics[width=.49\columnwidth]{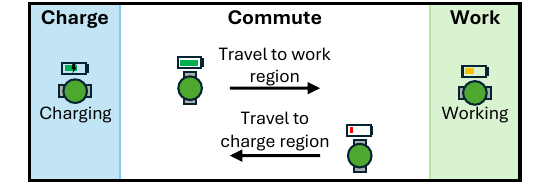}
        \label{fig:indiv_strat}
    }
    \subfloat[Cooperative Strategy]{
        \includegraphics[width=.49\columnwidth]{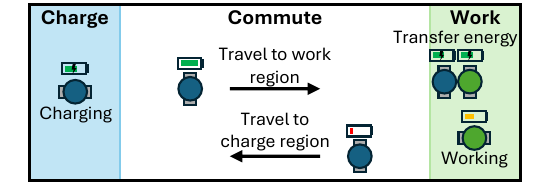}
        \label{fig::coop_strat}
    }  
    \caption{Energy replenishment strategies for robot swarms. (a) 
    Workers (green disks) perform work in the work region (green) and travel
    to the charge region (blue) to recharge.
    (b) 
    Dedicated chargers (blue disks) replenish the workers in the work region and travel to the charge region to recharge.
    Adapted from~\cite{Miyauchi}.
    }
    \label{fig:strategy_images}
\end{figure}

% Environment and individual actors
Consider a two-dimensional environment partitioned into a
    \emph{charge} region (blue),
    \emph{work} region (green), and
    \emph{commute} region (white),
        as shown in Fig. \ref{fig:strategy_images}.
It contains two types of robots: 
$n^\text{w}$ mobile working units, hereafter \emph{workers} (green disks) 
and $n^\text{c}$ mobile charging units, hereafter \emph{chargers} (blue disks).

Workers and chargers have finite energy storage capacity $q^\text{w}_{\text{max}}$ and $q^\text{c}_{\text{max}}$,
respectively.
At any time, a worker can either  work, rest, charge, move, or transfer (receiving energy from a charger).
While working, a worker performs one unit of work per unit time.
A charger can either move, rest, charge, or transfer (providing energy to workers).
Robots of either type can only charge within the charge region.
Workers can only work within the work region.
Let $\Delta_\text{commute}$ denote the units of time for a robot to move from the work to the charge region (or vice versa), assuming it follows an optimal trajectory (discounting obstacles).

To support core operations, all robots consume $\nu_{\text{min}}$ units of energy per unit time, independent of their current actions. 
While moving, they consume an additional $\nu_{\text{move}}$ units of energy per unit time. 
While working, they consume an additional $\nu_{\text{work}}$ units of energy per unit time.
Robots charge at a (gross) charging rate $\nu_{\text{charge}}$, resulting in an accumulation of (net) $\nu_{\text{charge}}-\nu_{\text{min}}$ units of energy per unit time.
During charger-to-worker energy transfer, a transfer loss is assumed.
Let $\xi \in \left(0,1\right]$ represent the fraction of energy successfully received by the worker, resulting in a $1-\xi$ transfer loss.
Consequently, a worker accumulates energy at a (gross) rate of $\nu_{\text{transfer}} = \xi \frac{1}{\xi} \nu_{\text{transfer}}$ (net $\nu_{\text{transfer}} - \nu_{\text{min}}$). To achieve this, the charger must expend energy at a rate of $\frac{1}{\xi} \nu_{\text{transfer}}$ energy per unit time per worker.
We assume that a charger can transfer energy simultaneously to an arbitrary number of nearby workers, so this rate applies to each worker individually.
We assume
$0 < \nu_{\text{min}} \ll \min\left(\nu_{\text{charge}}, \nu_{\text{move}}, \nu_{\text{work}}, \nu_{\text{transfer}} \right).$ 

In the following, we present individual and cooperative energy replenishing strategies.
Their primary objective is to maximize the work performed.
For either case, we assume all robots to initially reside within the work region.
Workers begin working, chargers start commuting to the charge region.

\subsection{Individual Strategy} 
The individual strategy (\indivstrat) and its analytical model are adapted from~\cite{Miyauchi}.
It assumes no chargers (i.e.~$n^\text{c}=0$). 
If a worker's energy reaches a critical threshold (while in the work region), the worker moves to the charge region.
Once the worker reaches the charge region, it charges.
Once its charge reaches its maximum capacity, the worker returns to the work region, and the next cycle begins.

To derive tight upper bounds for the performance, the model assumes a critical threshold of
$\left(\nu_{\text{move}}+\nu_{\text{min}}\right) \Delta_{\text{commute}}$ units of energy, implying the worker does not fully deplete its energy until the moment it reaches the charge region.
Initially, the worker's charge is assumed as $q^\text{w}_{\text{max}}-\left(\nu_{\text{move}}+\nu_{\text{min}} \right)\Delta_{\text{commute}}$ units of energy. 
Consequently, the worker performs work for a duration of $\Delta^\text{w}_{\text{work}} = \frac{q^\text{w}_{\text{max}} - 2\Delta_{\text{commute}}\left(\nu_{\text{move}}+\nu_{\text{min}} \right)}{\nu_{\text{work}}+\nu_{\text{min}}}.$
The strategy is sustainable if and only if $q^\text{w}_{\text{max}} \geq 2\Delta_{\text{commute}}(\nu_{\text{move}}+\nu_{\text{min}})$.

The duty cycle (the proportion of time the worker spends working) 
is given by $D^\text{w} = \frac{\Delta^\text{w}_{\text{work}}}{\Delta^\text{w}_{\text{cycle}}}$, where $\Delta^\text{w}_{\text{cycle}} = \Delta^\text{w}_{\text{work}} + 2\Delta_{\text{commute}} + \Delta^\text{w}_{\text{charge}}$ denotes the cycle duration and
$\Delta^\text{w}_{\text{charge}} = \frac{q^\text{w}_{\text{max}}}{\nu_{\text{charge}}-\nu_{\text{min}}}$ denotes the time it takes for a worker to charge.
The work performed by the swarm per cycle is $W = n^\text{w} D^\text{w}$, where $W=1$ is equivalent to one worker working for $100 \, \%$ of the cycle.
The energy efficiency of the swarm does not depend on the number of workers. It is defined as the proportion of the energy in a cycle that is used for work,
\begin{equation*}
    EE = \frac{n^\text{w} \Delta^\text{w}_{\text{work}} \nu_{\text{work}}}{n^\text{w}\left( q^\text{w}_{\text{max}} + \nu_{\text{min}} \Delta^\text{w}_{\text{charge}}\right)} = \frac{\Delta^\text{w}_{\text{work}} \nu_{\text{work}}}{q^\text{w}_{\text{max}} + \nu_{\text{min}} \Delta^\text{w}_{\text{charge}}},
\end{equation*}
where the denominator reflects that, in addition to replenishing its battery, the worker continues to consume energy at the rate of $\nu_{\text{min}}$ while charging.

\subsection{Cooperative Strategy}
The cooperative strategy (\coopstrat) pursues the same objective as \indivstrat\space and extends
the one in \cite{Miyauchi} by allowing for multi-worker charging. We use $n^\text{c} > 0$ chargers and $n^\text{w} = \zeta n^\text{c}$ workers, $\zeta \in \mathbb{N}$. All robots start within the work region.

Initially, each worker is assumed to have a charge level of $q^\text{w}_{\text{charged}} \leq q^\text{w}_{\text{max}}$ units of energy. It works for duration $\Delta^\text{w}_{\text{work}}$ units of time, then rests for $\Delta^\text{w}_{\text{rest}}$ units of time, awaiting the return of a charger.
Once a charger is nearby, a worker receives energy 
via transfer for a duration of $\Delta_{\text{transfer}}$. Then, 
the cycle repeats. Let $\Delta^\text{w}_{\text{cycle}} = \Delta^\text{w}_{\text{work}} + \Delta^\text{w}_{\text{rest}} + \Delta_{\text{transfer}}$ denote a cycle duration of the worker.

Initially, a charger has a charge of $\Delta_{\text{commute}}\ (\nu_{\text{move}} + \nu_{\text{min}}) + \Delta^\text{c}_{\text{rest}} \nu_{\text{min}}$ units of energy and starts commuting to the charge region. There, it rests for $\Delta^\text{c}_{\text{rest}}$ units of time, and then charges for $\Delta^\text{c}_{\text{charge}}$ units of time, reaching a charge level of 
 $q^\text{c}_{\text{charged}} \leq q^\text{c}_{\text{max}}$ units of energy.\footnote{We assume that all charger robots can replenish their energy simultaneously. Nevertheless, if $\Delta^\text{c}_{\text{rest}} > 0$, a robot does not charge while \emph{resting} in the charge region. This reflects possible congestion and device over-heating in real-world charging bases.}
 Next, the charger commutes to the work region. 
Upon arrival, it simultaneously transfers energy 
to $\zeta$ workers for $\Delta_{\text{transfer}}$ units of time.
After transfer, the cycle repeats.
Let $\Delta^\text{c}_{\text{cycle}} = 2\Delta_{\text{commute}} + \Delta^\text{c}_{\text{rest}} + \Delta^\text{c}_{\text{charge}} + \Delta_{\text{transfer}}$ denote a cycle duration of the charger.

Workers and chargers are meant to operate in a way that synchronizes their cycles, $\Delta^\text{w}_{\text{cycle}} = \Delta^\text{c}_{\text{cycle}}$.
The analytical model for \coopstrat\space is derived in the following.

\section{Model Derivation for Cooperative Strategy}
\label{sec:derivation}
All robots are assumed to be bodiless, precluding collisions. 
In the following, the capacity values $q^\text{c}_{\text{charged}}$ and $q^\text{w}_{\text{charged}}$ and time durations $\Delta_{\text{transfer}}$, $\Delta^\text{c}_{\text{charge}}$, $\Delta^\text{c}_{\text{rest}}$, $\Delta^\text{w}_{\text{work}}$ and $\Delta^\text{w}_{\text{rest}}$ for one charger supplying $\zeta$ workers are derived. Scaling to $n_c$ chargers and $n_w$ workers can be achieved by applying the model $n_c$ times. An overview of all variables used in Sections \ref{sec:derivation} and \ref{sec:validation} is provided in Table\,\ref{tab:variables}.

\begin{table}[tb]
    \centering
    \begin{tabular}{l|l|l}
    \hline
    Type & Variable & Description \\
    \hline
     & $n_\text{c}$ & Number of chargers \\
     & $\zeta$ & Worker-to-charger ratio \\
     & $q^\text{c}_{\text{max}}$ & Energy storage capacity of a charger   \\
     & $q^\text{w}_{\text{max}}$ & Energy storage capacity of a worker  \\
     & $\nu_{\text{min}}$ & Idle energy consumption rate   \\
     Specified & $\nu_{\text{move}}$ & Energy consumption rate during movement \\
     & $\nu_{\text{work}}$ & Energy consumption rate during work   \\
     & $\nu_{\text{charge}}$ & Energy charging rate   \\
     & $\nu_{\text{transfer}}$ & Energy transfer rate   \\
     & $\xi$ & Fraction of energy successfully received by the worker   \\
     & $\Delta_{\text{commute}}$ & Travel time between charging and working regions   \\
    \hline
    &$q^\text{c}_{\text{charged}}$ & Charge level of a charger   \\
    &$q^\text{w}_{\text{charged}}$ & Charge level of a worker   \\
    &$\Delta^\text{c}_{\text{charge}}$ & Charging time duration of a charger   \\
    Optimized&$\Delta^\text{c}_{\text{rest}}$ & Resting time of a charger   \\
    &$\Delta_{\text{transfer}}$ & Energy transfer time   \\
    &$\Delta^\text{w}_{\text{work}}$ & Working time of a worker   \\
    &$\Delta^\text{w}_{\text{rest}}$ & Resting time of a worker   \\
    \hline
    &$n_\text{w}$ & Number of workers   \\
    &$q^\text{c}_{\text{min}}$ & Minimum feasible energy storage capacity of a charger   \\
    &$q^\text{w}_{\text{min}}$ & Minimum feasible energy storage capacity of a worker   \\
    Dependent&$\tau$ & Charger-to-worker energy capacity ratio   \\
    &$\eta$ & Work-to-movement energy consumption ratio   \\
    &$\Delta^\text{c}_{\text{cycle}}$ & Cycle time of a charger   \\
    &$\Delta^\text{w}_{\text{cycle}}$ & Cycle time of a worker \\
    \hline
    \end{tabular}
    \caption{Overview of the variables used in Sections \ref{sec:derivation} and \ref{sec:validation}, including a brief description and whether they are specified, optimized by the \coopstrat \, model, or dependent on other variables.}
    \label{tab:variables}
\end{table}

The time $\Delta^\text{c}_{\text{charge}}$ depends on the amount of energy, the charging rate, and the rate at which energy is consumed while being idle.
\begin{equation}
\label{eq:delta_m_charge}\Delta^\text{c}_{\text{charge}}=\frac{q^\text{c}_{\text{charged}}}{\nu_{\text{charge}} - \nu_{\text{min}}}.
\end{equation}
The duration that the charger can transfer energy depends on its charged capacity, subtracting the energy it consumes for commuting and resting, how many workers it charges, the transfer rate and the amount of energy it consumes for being idle,
\begin{equation}
\label{eq:delta_transfer}
    \Delta_{\text{transfer}}
    =\frac{ q^\text{c}_{\text{charged}}- 2\Delta_{\text{commute}} \left(\nu_{\text{move}} +  \nu_{\text{min}}\right) - \Delta^\text{c}_{\text{rest}} \nu_{\text{min}}}{\frac{\zeta}{\xi} \nu_{\text{transfer}}  + \nu_{\text{min}}}.
\end{equation}
The durations between the transfer phases of chargers and workers must align,
\begin{equation}
\label{eq:delta_w_work_rest}
    \Delta^\text{w}_{\text{work}} + \Delta^\text{w}_{\text{rest}}  
    = 2\Delta_{\text{commute}} + \Delta^\text{c}_{\text{charge}} + \Delta^\text{c}_{\text{rest}}. 
\end{equation}
The amount of charge a worker receives directly depends on the duration of the transfer phase and is spent on working and resting,
\begin{equation}
\label{eq:c_w_charged}
    q^\text{w}_{\text{charged}} = \Delta_{\text{transfer}} \left(\nu_{\text{transfer}} - \nu_{\text{min}}\right) = \Delta^\text{w}_{\text{work}} \left(\nu_{\text{work}} + \nu_{\text{min}}\right) + \Delta^\text{w}_{\text{rest}}\nu_{\text{min}}.
\end{equation}
It is assumed that the charger's energy storage capacity satisfies $q^\text{c}_{\text{max}} \geq  q^\text{c}_{\text{min}}$ 
where $q^\text{c}_{\text{min}}$ is the minimum capacity required to supply all $\zeta$ workers with the energy they need to remain idle during the charger's return to the work region:
\begin{equation*}
\begin{aligned}
    q^\text{c}_{\text{min}}  \coloneq&2\Delta_{\text{commute}}\left(\nu_{\text{move}}+\nu_{\text{min}}\right)+\Delta_{\text{transfer}}\left(\frac{\zeta}{\xi} \nu_{\text{transfer}} + \nu_{\text{min}}\right)\\
    =& 2\Delta_{\text{commute}}\left(\nu_{\text{move}}+\nu_{\text{min}}\right) + \left(\frac{\zeta}{\xi} \nu_{\text{transfer}} + \nu_{\text{min}}\right) \\
    & \left(2\Delta_{\text{commute}} + \frac{q^\text{c}_{\text{min}}}{\nu_{\text{charge}} - \nu_{\text{min}}}\right) \frac{\nu_{\text{min}}}{\nu_{\text{transfer}} - \nu_{\text{min}}} \\
    =&\frac{2\Delta_{\text{commute}}(\nu_{\text{move}}+\nu_{\text{min}} + \nu_{\text{min}}\frac{\frac{\zeta}{\xi} \nu_{\text{transfer}} + \nu_{\text{min}}}{\nu_{\text{transfer}} - \nu_{\text{min}}})}{1- \frac{\nu_{\text{min}}}{\nu_{\text{charge}}-\nu_{\text{min}}}\frac{\frac{\zeta}{\xi} \nu_{\text{transfer}} + \nu_{\text{min}}}{\nu_{\text{transfer}} - \nu_{\text{min}}}}
\end{aligned}
\end{equation*}
where we exploit that the workers need to be idle at all times, that is, their energy storage capacity satisfies 
$q^\text{w}_{\text{max}} \geq q^\text{w}_{\text{min}} \coloneqq \left(2\Delta_{\text{commute}} + \frac{q^\text{c}_{\text{min}}}{\nu_{\text{charge}} - \nu_{\text{min}}}\right)\nu_{\text{min}}$, and $ \Delta_{\text{transfer}} = \frac{q^\text{w}_{\text{min}}}{\nu_{\text{transfer}} - \nu_{\text{min}}}$ based on \eqref{eq:c_w_charged}.
We distinguish between two cases.

\subsection{Charger Cannot Fully Recharge All Workers}
In this case, chargers are being charged fully, $q^\text{c}_{\text{charged}}= q^\text{c}_{\text{max}}$.
We solve for $\Delta_{\text{transfer}}$, all other variables can then be obtained using \eqref{eq:delta_m_charge}--\eqref{eq:c_w_charged}.
We distinguish between two subcases, depending on whether the charger or the worker rests while waiting for the other.
\subsubsection{The workers cannot work longer than the charger requires to recharge and return.}
In this case, $\Delta^\text{c}_{\text{rest}}=0$, $\Delta^\text{w}_{\text{rest}}\geq 0$, and $\Delta^\text{c}_{\text{charge}}$ as in \eqref{eq:delta_m_charge}.
The charger can charge the workers for at most
\begin{equation}
\label{eq:case1.1:delta_transfer}
    \Delta_{\text{transfer}}\overset{\eqref{eq:delta_transfer}}{=}\frac{ q^\text{c}_{\text{max}}- 2\Delta_{\text{commute}} \left(\nu_{\text{move}} + \nu_{\text{min}}\right)}{\frac{\zeta}{\xi} \nu_{\text{transfer}}  + \nu_{\text{min}}}
\end{equation}
which leads to charging the worker with $q^\text{w}_{\text{charged}}$ as in \eqref{eq:c_w_charged}.
Moreover, workers need to balance their energy between working and resting. Some of their energy is needed to support core operations ($\nu_{\text{min}}$) during working and resting.
The remaining energy can then be devoted to working ($\nu_{\text{work}}$), yielding
$\Delta^\text{w}_{\text{work}} = \frac{q^\text{w}_{\text{charged}} - (\Delta^\text{c}_{\text{charge}} + 2 \Delta_{\text{commute}}) \nu_{\text{min}}}{\nu_{\text{work}}}$
and $\Delta^\text{w}_{\text{rest}} = \left(\Delta^\text{c}_{\text{charge}} + 2 \Delta_{\text{commute}}\right) - \Delta^\text{w}_{\text{work}}.$

\subsubsection{The workers can work longer than the charger requires to recharge and return.}
In this case, $\Delta^\text{c}_{\text{rest}}\geq 0$, $\Delta^\text{w}_{\text{rest}} = 0$, and $\Delta^\text{c}_{\text{charge}}$ as in \eqref{eq:delta_m_charge}. 
The time the worker can work depends on the energy transferred by the charger, 
\begin{equation}
\label{eq:case1.2:delta_w_work}
    \Delta^\text{w}_{\text{work}} = \frac{q^\text{w}_{\text{charged}}}{\nu_{\text{work}} + \nu_{\text{min}}} \overset{\eqref{eq:c_w_charged}}{=} \frac{\Delta_{\text{transfer}} \left(\nu_{\text{transfer}} - \nu_{\text{min}}\right)}{\nu_{\text{work}} + \nu_{\text{min}}}.
\end{equation}
The time the charger rests can be expressed through $\Delta_{\text{transfer}}$ by reordering \eqref{eq:delta_transfer}.
The cycle duration of the worker and the charger must be equal, $\Delta^\text{w}_{\text{work}} = 2\Delta_{\text{commute}} + \Delta^\text{c}_{\text{charge}} + \Delta^\text{c}_{\text{rest}}$.
Inserting \eqref{eq:case1.2:delta_w_work} and $\Delta^\text{c}_{\text{rest}}$ obtained by \eqref{eq:delta_transfer}
 results in
\begin{equation*}
    \begin{aligned}
        \Delta^\text{w}_{\text{work}} - \Delta^\text{c}_{\text{rest}} 
        =& \Delta_{\text{transfer}} \left(\frac{\nu_{\text{transfer}} - \nu_{\text{min}}}{\nu_{\text{work}} + \nu_{\text{min}}} + \frac{\frac{\zeta}{\xi} \nu_{\text{transfer}}  + \nu_{\text{min}}}{\nu_{\text{min}}}\right) \\
        -& \frac{q^\text{c}_{\text{max}} - 2\Delta_{\text{commute}} \left(\nu_{\text{move}} + \nu_{\text{min}}\right)}{\nu_{\text{min}}} 
        = 2\Delta_{\text{commute}} + \Delta^\text{c}_{\text{charge}}.
    \end{aligned}
\end{equation*}
Combining with \eqref{eq:delta_m_charge} 
and solving for the transfer duration $\Delta_{\text{transfer}}$ yields
\begin{equation}
\label{eq:case1.2:delta_transfer}
\Delta_{\text{transfer}}= \frac{q^\text{c}_{\text{max}}  \frac{\nu_{\text{charge}}}{\nu_{\text{charge}} - \nu_{\text{min}}} - 2\Delta_{\text{commute}}\nu_{\text{move}}}{\nu_{\text{min}}\frac{\nu_{\text{transfer}} - \nu_{\text{min}}}{\nu_{\text{work}} + \nu_{\text{min}}} + \frac{\zeta}{\xi} \nu_{\text{transfer}}  + \nu_{\text{min}}} \\
\end{equation}
which can then be used to obtain $\Delta^\text{c}_{\text{rest}}$, $q^\text{w}_{\text{charged}}$ and $\Delta^\text{w}_{\text{work}}$ using \eqref{eq:delta_transfer}, \eqref{eq:c_w_charged} and
\eqref{eq:case1.2:delta_w_work}, respectively. 

\subsection{Charger Can Fully Recharge All Workers}
In this case, all $\zeta$ workers are fully recharged by the charger in the transfer time
\begin{equation}
\label{eq:case2:delta_transfer}
    \Delta_{\text{transfer}}=\frac{q^\text{w}_{\text{max}}}{\nu_{\text{transfer}} - \nu_{\text{min}}}
\end{equation}
which leads to $q^\text{w}_{\text{charged}}=q^\text{w}_{\text{max}}$.
However, this does not necessarily mean that the worker can remain active the entire time. If the charger's recharging and commuting time exceeds the time that the worker can work even at maximum capacity $q^\text{w}_{\text{max}}$, the worker still requires a resting period.
Therefore, we must again distinguish between these two subcases. 
We solve for $q^\text{c}_{\text{charged}}$, all other variables can then be obtained using \eqref{eq:delta_m_charge}--\eqref{eq:c_w_charged}.

\subsubsection{The workers cannot work longer than the charger requires to recharge and return.}
In this case, $\Delta^\text{w}_{\text{rest}} \geq 0$ and $\Delta^\text{c}_{\text{rest}} = 0$  
as the charger needs to return as soon as possible. Consequently, the charger accumulates
\begin{equation}
\label{eq:case2.1:c_m_charged}
\begin{aligned}
    q^\text{c}_{\text{charged}}&=2 \Delta_{\text{commute}}   \left(\nu_{\text{move}} + \nu_{\text{min}}\right)
    + \left(\frac{\zeta}{\xi} \nu_{\text{transfer}} + \nu_{\text{min}}\right) \Delta_{\text{transfer}} \\
    &=2  \Delta_{\text{commute}}  \left(\nu_{\text{move}} + \nu_{\text{min}}\right)  
    + q^\text{w}_{\text{max}} \frac{\frac{\zeta}{\xi} \nu_{\text{transfer}} + \nu_{\text{min}}}{\nu_{\text{transfer}} - \nu_{\text{min}}} \\
\end{aligned}
\end{equation}
in time $\Delta^\text{c}_{\text{charge}}$ \eqref{eq:delta_m_charge}.
Moreover, we have
$\Delta^\text{w}_{\text{work}} = \frac{q^\text{w}_{\text{charged}} - (\Delta^\text{c}_{\text{charge}} + 2 \Delta_{\text{commute}}) \nu_{\text{min}}}{\nu_{\text{work}}}$ \eqref{eq:c_w_charged}
and $\Delta^\text{w}_{\text{rest}} = \left(\Delta^\text{c}_{\text{charge}} + \allowbreak 2 \Delta_{\text{commute}}\right) - \Delta^\text{w}_{\text{work}}$ \eqref{eq:delta_w_work_rest}.

\subsubsection{The workers can work longer than the charger requires to recharge and return.}
In this case, it holds that $\Delta^\text{w}_{\text{rest}} = 0$
as the worker can work at least as long as the duration the charger needs to recharge and commute. The worker can work for $\Delta^\text{w}_{\text{work}} = \frac{q^\text{w}_{\text{max}}}{\nu_{\text{work}}+\nu_{\text{min}}}$.
The charger requires the same total duration for charging, commuting, and resting as the worker does for working, $\Delta^\text{w}_{\text{work}} = 2\Delta_{\text{commute}} + \Delta^\text{c}_{\text{charge}} + \Delta^\text{c}_{\text{rest}}$
leading to
\begin{equation}
\label{eq:case2:delta_m_rest}
    \Delta^\text{c}_{\text{rest}} = \frac{q^\text{w}_{\text{max}}}{\nu_{\text{work}}+\nu_{\text{min}}} - 2\Delta_{\text{commute}} - \Delta^\text{c}_{\text{charge}}.
\end{equation}
Combining \eqref{eq:delta_transfer} with \eqref{eq:delta_m_charge}, \eqref{eq:case2:delta_transfer} and \eqref{eq:case2:delta_m_rest} yields a formula for $q^\text{c}_{\text{charged}}$ that only depends on known mission parameters
\begin{equation}
\label{eq:case2.2:c_m_charged_calculated}
    \begin{aligned}
        q^\text{c}_{\text{charged}}
        &= 2 \Delta_{\text{commute}} \nu_{\text{move}} \frac{\nu_{\text{charge}} - \nu_{\text{min}}}{\nu_{\text{charge}}}  \\
        &+ q^\text{w}_{\text{max}} \frac{\nu_{\text{charge}} - \nu_{\text{min}}}{\nu_{\text{charge}}}  \left(\frac{\frac{\zeta}{\xi} \nu_{\text{transfer}} + \nu_{\text{min}}}{\nu_{\text{transfer}} - \nu_{\text{min}}} + \frac{\nu_{\text{min}}}{\nu_{\text{work}}+\nu_{\text{min}}}\right).
    \end{aligned}
\end{equation}
$\Delta^\text{c}_{\text{charge}}$ can then be obtained by using \eqref{eq:delta_m_charge} and $\Delta^\text{c}_{\text{rest}}$ based on \eqref{eq:case2:delta_m_rest}.

\subsection{Combining All Cases}
In the first case, $q^\text{c}_{\text{charged}} = q^\text{c}_{\text{max}}$ holds. In the second case, either \eqref{eq:case2.1:c_m_charged} or \eqref{eq:case2.2:c_m_charged_calculated} applies, depending on the subcase. By rearranging \eqref{eq:case2.2:c_m_charged_calculated} in the form of \eqref{eq:case2.1:c_m_charged}, both can be combined to
\begin{equation*}
    \begin{aligned}
        q^\text{c}_{\text{charged,case2}}
        &= 2 \Delta_{\text{commute}}  \left(\nu_{\text{move}} + \nu_{\text{min}}\right) + q^\text{w}_{\text{max}} \frac{\frac{\zeta}{\xi} \nu_{\text{transfer}} + \nu_{\text{min}}}{\nu_{\text{transfer}} - \nu_{\text{min}}}\\
        &+ \nu_{\text{min}}\max\Bigg(0, \frac{q^\text{w}_{\text{max}}}{\nu_{\text{work}}+\nu_{\text{min}}} \frac{\nu_{\text{charge}}-\nu_{\text{min}}}{\nu_{\text{charge}}} \\
        &- 2 \Delta_{\text{commute}} \left(1 + \frac{\nu_{\text{move}}}{\nu_{\text{charge}}}\right)
        - \frac{q^\text{w}_{\text{max}}}{\nu_{\text{charge}}} \frac{\frac{\zeta}{\xi} \nu_{\text{transfer}} + \nu_{\text{min}}}{\nu_{\text{transfer}} - \nu_{\text{min}}}\Bigg).  \\
    \end{aligned}
\end{equation*}
Combining the two cases results in $q^\text{c}_{\text{charged}} = \min\left(q^\text{c}_{\text{max}}, q^\text{c}_{\text{charged,case2}}\right)$
which directly yields the charging duration $\Delta^\text{c}_{\text{charge}}$ for the charger through \eqref{eq:delta_m_charge}.
Next, $\Delta_{\text{transfer}}$ can be calculated. In the first case, either \eqref{eq:case1.1:delta_transfer} or \eqref{eq:case1.2:delta_transfer} applies. In the second case, \eqref{eq:case2:delta_transfer} applies, which is also the maximum that $\Delta_{\text{transfer}}$ can reach. Bringing \eqref{eq:case1.2:delta_transfer} in the form of \eqref{eq:case1.1:delta_transfer} and combining them yields
\begin{equation*}
    \begin{aligned}
        \Delta_{\text{transfer,case1}}
        &=\frac{ q^\text{c}_{\text{max}}- 2\Delta_{\text{commute}} \left(\nu_{\text{move}} + \nu_{\text{min}}\right)}{\frac{\zeta}{\xi} \nu_{\text{transfer}}  + \nu_{\text{min}}} \\
        &- \frac{\nu_{\text{min}}}{\frac{\zeta}{\xi} \nu_{\text{transfer}}  + \nu_{\text{min}}} \max\Bigg(0, \frac{q^\text{c}_{\text{max}}- 2\Delta_{\text{commute}} \left(\nu_{\text{move}} + \nu_{\text{min}}\right)}{\nu_{\text{min}}}
        \\
        &- \frac{q^\text{c}_{\text{max}}\frac{\nu_{\text{charge}}}{\nu_{\text{charge}} - \nu_{\text{min}}}   - 2\Delta_{\text{commute}}\nu_{\text{move}}}{\nu_{\text{min}} + \frac{\nu_{\text{min}}^2}{\nu_{\text{work}} + \nu_{\text{min}}} \frac{\nu_{\text{transfer}}  - \nu_{\text{min}}}{\frac{\zeta}{\xi} \nu_{\text{transfer}}  + \nu_{\text{min}}}} \Bigg).
    \end{aligned}
\end{equation*}
Combining the two cases yields $\Delta_{\text{transfer}} = \min \left(\Delta_{\text{transfer,case1}}, \allowbreak\frac{q^\text{w}_{\text{max}}}{\nu_{\text{transfer}} - \nu_{\text{min}}}\right)$.
$q^\text{w}_{\text{charged}}$ is obtained through \eqref{eq:c_w_charged}.
Using \eqref{eq:delta_transfer} yields 
\begin{equation*}
    \Delta^\text{c}_{\text{rest}} = \frac{q^\text{c}_{\text{charged}} - 2\Delta_{\text{commute}} \left(\nu_{\text{move}} + \nu_{\text{min}}\right) - \Delta_{\text{transfer}} \left(\frac{\zeta}{\xi} \nu_{\text{transfer}}  + \nu_{\text{min}}\right)}{\nu_{\text{min}}}
\end{equation*}
where the charger's energy storage capacity that is left for resting is divided by the energy consumption rate for being idle.
Finally, we use \eqref{eq:delta_w_work_rest} and \eqref{eq:c_w_charged}
to obtain $\Delta^\text{w}_{\text{work}} = \frac{q^\text{w}_{\text{charged}}}{\nu_{\text{work}}} - \left(\Delta^\text{c}_{\text{charge}} + 2 \Delta_{\text{commute}} + \Delta^\text{c}_{\text{rest}}\right) \frac{\nu_{\text{min}}}{\nu_{\text{work}}}$
and 
$\Delta^\text{w}_{\text{rest}} = \frac{q^\text{w}_{\text{charged}}}{\nu_{\text{min}}} - \Delta^\text{w}_{\text{work}} \frac{\nu_{\text{work}} + \nu_{\text{min}}}{\nu_{\text{min}}}.$
Analogously to \indivstrat, the duty cycle 
$D^\text{w}=\frac{\Delta^\text{w}_{\text{work}}}{\Delta^\text{w}_{\text{cycle}}}=\frac{\Delta^\text{w}_{\text{work}}}{\Delta^\text{c}_{\text{cycle}}}$
of a worker is defined as the proportion of time during a cycle that is spent on working.
The overall performed work of the system during a cycle is again defined as $W= n^\text{w} D^\text{w}$,
where $W=1$ equals one worker working for $100\,\%$ of a cycle's duration.
The energy efficiency is defined as the ratio of the energy used for work and the one drawn by the chargers in a cycle,
\begin{equation}
    EE = \frac{n^\text{w} \Delta^\text{w}_{\text{work}} \nu_{\text{work}}}{n^\text{c} (q^\text{c}_{\text{charged}} + \Delta^\text{c}_{\text{charge}}\nu_{\text{min}})} = \frac{\zeta \Delta^\text{w}_{\text{work}} \nu_{\text{work}}}{q^\text{c}_{\text{charged}} + \Delta^\text{c}_{\text{charge}}\nu_{\text{min}}}.
\end{equation}
Notably, as in \indivstrat, the energy efficiency does not depend on the number of workers $n^\text{w}$.
\begin{theorem}
Consider the \coopstrat\space scenario as described in Section~\ref{sec:problem_formulation} subject to the constraints \eqref{eq:delta_m_charge}--\eqref{eq:c_w_charged}. 
Then, the derived analytical model maximizes $D^\text{w}$ and $EE$ over the feasible set.
\end{theorem}
\begin{proof}[Outline]
Applying \eqref{eq:delta_m_charge}--\eqref{eq:c_w_charged} we obtain
\begin{equation*}
    \begin{aligned}
        D^\text{w}&=\frac{\Delta^\text{w}_{\text{work}}}{\Delta^\text{w}_{\text{cycle}}} 
    =\frac{\Delta^\text{w}_{\text{work}}}{\Delta^\text{w}_{\text{work}} + \Delta^\text{w}_{\text{rest}} + \Delta_{\text{transfer}}}
    \overset{\eqref{eq:c_w_charged}}{=} \frac{ \nu_{\text{transfer}} - \nu_{\text{min}}}{\nu_{\text{transfer}} + \nu_{\text{work}} + \nu_{\text{transfer}} \frac{\Delta^\text{w}_{\text{rest}}}{\Delta^\text{w}_{\text{work}}}} \\
    EE &= \frac{\zeta \nu_{\text{work}}}{\frac{\left(\frac{\zeta}{\xi} \nu_{\text{transfer}} + \nu_{\text{min}}\right)\nu_{\text{work}}}{\nu_{\text{transfer}} - \nu_{\text{min}}}  + \frac{2 \Delta_{\text{commute}} \nu_{\text{move}}}{\Delta^\text{w}_{\text{work}}} + \nu_{\text{min}}  \frac{\nu_{\text{transfer}}\left(1 + \frac{\zeta}{\xi}\right)}{\nu_{\text{transfer}} - \nu_{\text{min}}} \left( 1+ \frac{\Delta^\text{w}_{\text{rest}}}{\Delta^\text{w}_{\text{work}}}\right)}.
    \end{aligned}
\end{equation*}
Let $f\left(\Delta^\text{w}_{\text{work}},\Delta^\text{w}_{\text{rest}}\right)$ and $g\left(\Delta^\text{w}_{\text{work}},\Delta^\text{w}_{\text{rest}}\right)$ be the denominators of $D^\text{w}$ and $EE$. Maximizing $D^\text{w}$ and $EE$ means minimizing $f$ and $g$. The (bounded) feasible space for $\Delta^\text{w}_{\text{work}},\Delta^\text{w}_{\text{rest}}$ is defined by the lower bounds $\Delta^\text{w}_{\text{work}},\Delta^\text{w}_{\text{rest}},\Delta^\text{c}_{\text{rest}} \geq 0$ (for $f,g: \Delta^\text{w}_{\text{work}}>0$) and the upper bounds $q^\text{w}_{\text{charged}} \leq q^\text{w}_{\text{max}}$, $q^\text{c}_{\text{charged}} \leq q^\text{c}_{\text{max}}$ which can all be expressed as linear combinations of $\Delta^\text{w}_{\text{work}},\Delta^\text{w}_{\text{rest}}$ using \eqref{eq:delta_m_charge}--\eqref{eq:c_w_charged} (omitted due to length). Moreover, the upper bounds are strictly monotonically decreasing in $\Delta^\text{w}_{\text{work}}$, i.e., at the border it holds for $\Delta^\text{w}_{\text{work},2} > \Delta^\text{w}_{\text{work},1} \to \Delta^\text{w}_{\text{rest},2} < \Delta^\text{w}_{\text{rest},1}$. For $\Delta^\text{w}_{\text{work}} > 0$, it holds that  $\partial_{\Delta^\text{w}_{\text{work}}}f,\partial_{\Delta^\text{w}_{\text{work}}}g < 0$ for $\Delta^\text{w}_{\text{rest}} > 0$ ($\partial_{\Delta^\text{w}_{\text{work}}}f=0,\partial_{\Delta^\text{w}_{\text{work}}}g < 0$ for $\Delta^\text{w}_{\text{rest}} = 0$) 
which implies that any minimum must lie on the boundary of the feasible set.
$\Delta^\text{w}_{\text{work}} = 0$ can be excluded as $\Delta^\text{w}_{\text{work}} \to 0$ maximizes $f$ and $g$. 
For cases where $\Delta^\text{w}_{\text{rest}}=0$ bounds the feasible space, all admissible $\Delta^\text{w}_{\text{work}}$ minimize $f$, but only the maximum admissible $\Delta^\text{w}_{\text{work}}$ also minimizes $g$. $\Delta^\text{c}_{\text{rest}}=0$ can be expressed as $\Delta^\text{w}_{\text{rest}} = a\Delta^\text{w}_{\text{work}} + b, b > 0$. Inserting this into $f$ and $g$ shows that the minimum of $f$ and $g$ is always reached for the maximum admissible $\Delta^\text{w}_{\text{work}}$.  
Due to the strictly monotonically decreasing nature of the upper boundaries, the admissible maximum $\Delta^\text{w}_{\text{work}}$ is located at the intersection between the lower bound $x$ and upper bound $y$, $(x,y) \in \{\Delta^\text{c}_{\text{rest}} = 0, \Delta^\text{w}_{\text{rest}} = 0\}\times\{q^\text{w}_{\text{charged}} = q^\text{w}_{\text{max}}$, $q^\text{c}_{\text{charged}} = q^\text{c}_{\text{max}}\}$ that bounds the feasible space.
By deriving the variables for every possible intersection $(x,y)$, the model ensures that the solution always lies on whichever pair of bounds is active, thus maximizing $D^\text{w}$ and $EE$. 
\end{proof}

\section{Model Validation}
\label{sec:validation}
\begin{figure}[t]
    \centering
    \includegraphics[width=\linewidth]{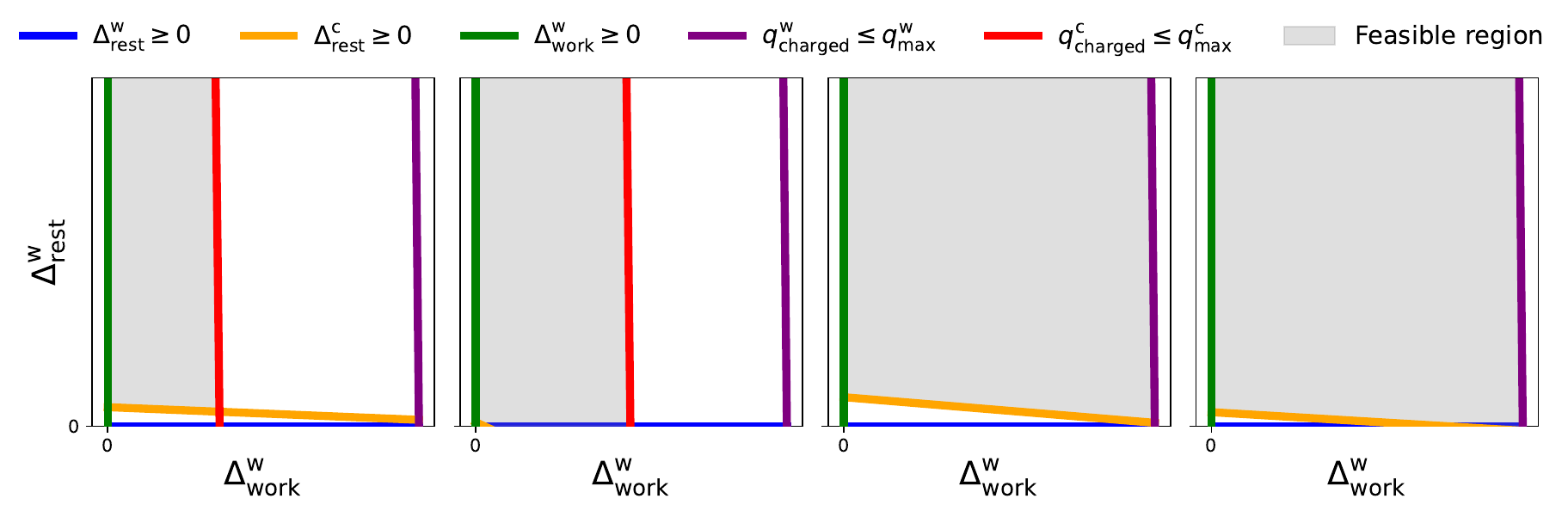}
    \caption{Feasible region in gray for $\Delta^\text{w}_{\text{work}}$ and $\Delta^\text{w}_{\text{rest}}$ for the four configurations used in Section~\ref{sec:validation}, corresponding to the four cases of how the constraints presented in Section~\ref{sec:derivation} can bound the feasible region.}
    \label{fig:all_cases}
\end{figure}

To validate the \coopstrat -model, physics-based simulations using ARGoS~\cite{pinciroli2012argos} and the e-puck \cite{mondada2009epuck} platform were performed. 
Charge and work regions are each of dimension 0.3\,m$\times$1.6\,m.
The two regions were separated by a distance determined by $\Delta_{\text{commute}}$ and the maximum velocity of the robot. For a detailed description of the simulation, refer to \cite{Miyauchi}.
Each simulation ran for one simulated week. 
For the supercapacitor, we use $q^\text{w}_{\text{cap,max}}=3060$, $\nu_{\text{cap,charge}} = 
191.25/\si{\second}$ and $\xi_{\text{cap}} = 0.5$~\cite{liu2025capbot}.
For the battery, we use $q^\text{w}_{\text{bat,max}} = 10800$, $\nu_{\text{bat,charge}} = 
1.2/\si{\second}$ \cite{gctronic_e-puck2_wiki} and $\xi_{\text{bat}} = 0.99$ \cite{en15030674}.
In both cases, $\nu_{\text{transfer}} = \nu_{\text{charge}}$ is assumed.
Robots always have a base energy consumption rate of $\nu_{\text{min}}=0.005/\si{\second}$. When moving, they consume an additional $\nu_{\text{move}} = 1/\si{\second}$. 
Furthermore, when working, they consume $\eta$ times as much energy as when moving, i.e., $\nu_{\text{work}} = \eta \nu_{\text{move}}$. Let $\tau = q^\text{c}_{\text{max}} / q^\text{w}_{\text{max}}$.
Robots using supercapacitors were simulated in four configurations, corresponding to the four cases 
in Section~\ref{sec:derivation}, with parameters 
$\left(\tau, \zeta, \eta, \Delta_{\text{commute}}\right)$: $(3, 4, 8, 190)$, $(5, 5, 1, 40)$, $(7, 3, 5, 290)$, and $(8, 2, 7, 140)$. Fig.~\ref{fig:all_cases} shows how the feasible region is bounded in all four cases. 
The second configuration was also simulated with robots using batteries, where the first case applied, in which the charger was fully charged and workers were resting. 
For initialization, the model was used to inform the simulation about the starting conditions of workers and chargers.
The analytical model predicts values accurately under ideal motion, but since robots in the physics-based simulation cannot perfectly follow the shortest path, the predicted values ($q^\text{c}_{\text{charged}}$, $\Delta^\text{c}_{\text{charge}}$, and $\Delta^\text{w}_{\text{rest}}$) were slightly adjusted to be conservative.

The four configurations using a supercapacitor showed maximum errors of $0.24\,\si{\percent}$, $1.59\,\si{\percent}$, $0.52\,\si{\percent}$, and $0.53\,\si{\percent}$, respectively. The configuration using a battery showed a maximum error of $0.03\,\si{\percent}$. 
A video of the simulation with parameters $(5, 5, 1, 40)$ for supercapacitors is available at \cite{RauGit}.
This confirms that the simulations closely matched the model, validating its applicability to the cooperative energy-sharing strategy.

The  model was compared against two optimizers, \texttt{trust-constr} implemented in SciPy~\cite{2020SciPy-NMeth} and Ipopt~\cite{ipopt} implemented via CasADi~\cite{casadi}. Both were used with default configurations, except that bound relaxation in Ipopt was disabled. According to the original problem definition in Section~\ref{sec:problem_formulation}, the optimizers maximized 
$D^\text{w}$ under the constraints described in Sections~\ref{sec:problem_formulation} and \ref{sec:derivation}, that is
\begin{equation*}
    \begin{aligned}
        \max_{q^\text{c}_{\text{charged}}, q^\text{w}_{\text{charged}}, \mathbf{\Delta}} \quad & D^\text{w}\\
\text{s.t.}\quad 
& \text{\eqref{eq:delta_m_charge}--\eqref{eq:c_w_charged}} \text{, } \mathbf{0} \leq \mathbf{\Delta},\\
& 0 \leq q^\text{c}_{\text{charged}} \leq q^\text{c}_{\text{max}} \text{, } 0 \leq q^\text{w}_{\text{charged}} \leq q^\text{w}_{\text{max}}
    \end{aligned}
\end{equation*}
where $\mathbf{\Delta} = \left[\Delta_{\text{transfer}}, \Delta^\text{c}_{\text{charge}}, \Delta^\text{c}_{\text{rest}}, \Delta^\text{w}_{\text{work}}, \Delta^\text{w}_{\text{rest}}\right]^\top$.

For all combinations of $\tau, \zeta \in \{1, \dots, 10\}$, $\eta \in \{0.5, 1, 2, 3, 4, 5\}$ and $\Delta_{\text{commute}} \in \{5, 10, \dots, 100, 150,\dots, 1000, 1500, \dots, 10000\}$ using the above mentioned values for the supercapacitor, the configurations were tested for feasibility using the equations derived in Section~\ref{sec:derivation}, resulting in $29\,802$ feasible configurations. For each of these configurations, the analytical model and both optimizers calculated the resulting values. 
The initial guesses were set to $\Delta^\text{c}_{\text{rest}} = \Delta^\text{w}_{\text{rest}} = 0$, $q^\text{c}_{\text{charged}}= q^\text{c}_{\text{max}}$, $q^\text{w}_{\text{charged}}= q^\text{w}_{\text{max}}$ and $\Delta^\text{c}_{\text{charge}}$ and $\Delta_{\text{transfer}}$ according to Eq.~\eqref{eq:delta_m_charge} and Eq.~\eqref{eq:c_w_charged}. $\Delta^\text{w}_{\text{work}}$ was set to zero or $q^\text{w}_{\text{max}}/\left(\nu_{\text{work}} + \nu_{\text{min}}\right)$ following Eq.~\eqref{eq:c_w_charged}. For cases where a solver did not converge, $D^\text{w}$ and $EE$ were set to zero, such that the reported means are taken over all feasible configurations. Computation time was evaluated only over converged cases.
The results are shown in Table~\ref{tab:optimizer_comparison}. 
Notably, the optimizers never achieved higher values of $D^\text{w}$ or $EE$ than the analytical model. Furthermore, \texttt{trust-constr} failed to find a feasible solution in up to $40\,\si{\percent}$ of feasible cases, depending on the initial guess. Ipopt converged in all cases but did not reliably recover the optimal solution. Both optimizers required substantially more computation time than the analytical model, with Ipopt requiring on average more than $290\times$ and \texttt{trust-constr} more than $6\,700\times$ the computation time of the analytical solution. These results underscore the value of the closed-form solution derived above as numerical optimizers neither guarantee convergence nor optimal solutions, and incur orders of magnitude higher computational cost. All computations were performed on an Intel Core Ultra~9 185H 
(base clock $2.3\,\si{\giga\hertz}$, $64\,\si{\giga\byte}$\ RAM).
The source code for model and simulation is available at \cite{RauGit}.
\begin{table}[t]
    \centering
    \begin{tabular}{c|c|c|c|c|c|c}
    \hline
         & Init. $\Delta^\text{w}_{\text{work}}$ & Success Rate & Mean $D^\text{w}$ & Mean $EE$ & Mean Time & Median Time 
        \\  \hline
        Analytical & -- & $\mathbf{100.00\,\si{\percent}}$ & $\mathbf{62.06\,\si{\percent}}$ & $\mathbf{41.03\,\si{\percent}}$ & $\mathbf{28.68 \, \si{\micro\second}}$ & $\mathbf{25.75 \, \si{\micro\second}}$ \\
         \hline
        \texttt{trust-} & $0$ & $59.22\,\si{\percent}$ & $35.89\,\si{\percent}$ & $24.09\,\si{\percent}$ & $426.82 \, \si{\milli\second}$ & $231.89 \, \si{\milli\second}$ \\
        \texttt{constr}& $\frac{q^\text{w}_{\text{max}}}{\nu_{\text{work}} + \nu_{\text{min}}}$ & $90.07\,\si{\percent}$ & $61.29\,\si{\percent}$ & $38.81\,\si{\percent}$ & $178.83 \, \si{\milli\second}$ & $65.35 \, \si{\milli\second}$ \\
         [3pt]\hline
        Ipopt & $0$ & $\mathbf{100.00\,\si{\percent}}$ & $62.00\,\si{\percent}$ & $40.71\,\si{\percent}$ & $7.09 \, \si{\milli\second}$ & $5.79 \, \si{\milli\second}$ \\
         & $\frac{q^\text{w}_{\text{max}}}{\nu_{\text{work}} + \nu_{\text{min}}}$ & $\mathbf{100.00\,\si{\percent}}$ & $61.86\,\si{\percent}$ & $40.72\,\si{\percent}$ & $9.85 \, \si{\milli\second}$ & $8.01\,\si{\milli\second}$\\
         [3pt]
         \hline
    \end{tabular}
    
    \caption{
    Convergence rate, mean $D^\text{w}$ and $EE$ (over all feasible configurations, 
    with non-converged cases set to zero), and mean and median computation time (over converged cases only) of \texttt{trust-constr} and Ipopt
    compared to the analytical solution, for two 
    different initial guesses.  
    Model and optimizers were applied to $29\,802$ feasible 
    configurations, demonstrating that the analytical model outperforms both optimizers across all metrics.
    }
    \label{tab:optimizer_comparison}
\end{table}

\begin{figure}[tb]
    \centering
    \includegraphics[width=.99\textwidth]{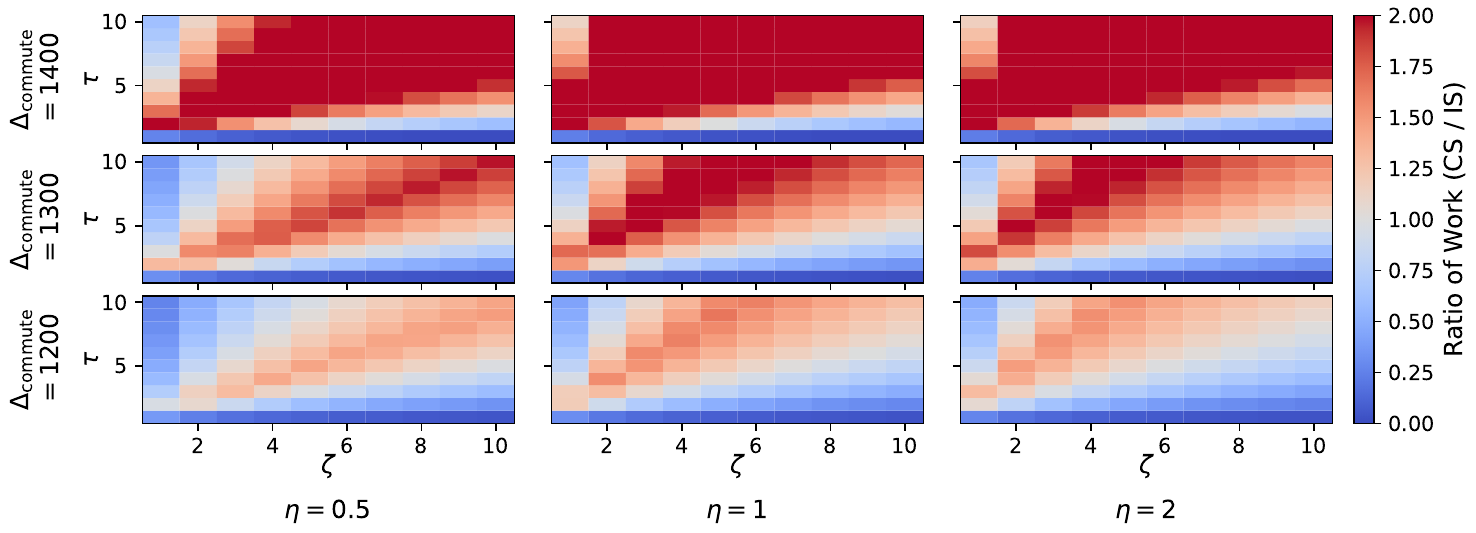}    
    \caption{Comparison of the ratio of the work performed by a supercapacitor-based swarm for \coopstrat\space vs. \indivstrat\space using $\Delta_{\text{commute}} \in \{1200, 1300, 1400\}$, $\eta \in \{0.5, 1, 2\}$ and $\tau, \zeta \in \{1, \dots, 10\}$.}
    \label{fig:supercap_strat1_vs_strat2}
\end{figure}

\section{Model Predictions}
\label{sec:results}
\begin{figure}[t]
    \centering
    \includegraphics[width=.99\linewidth]{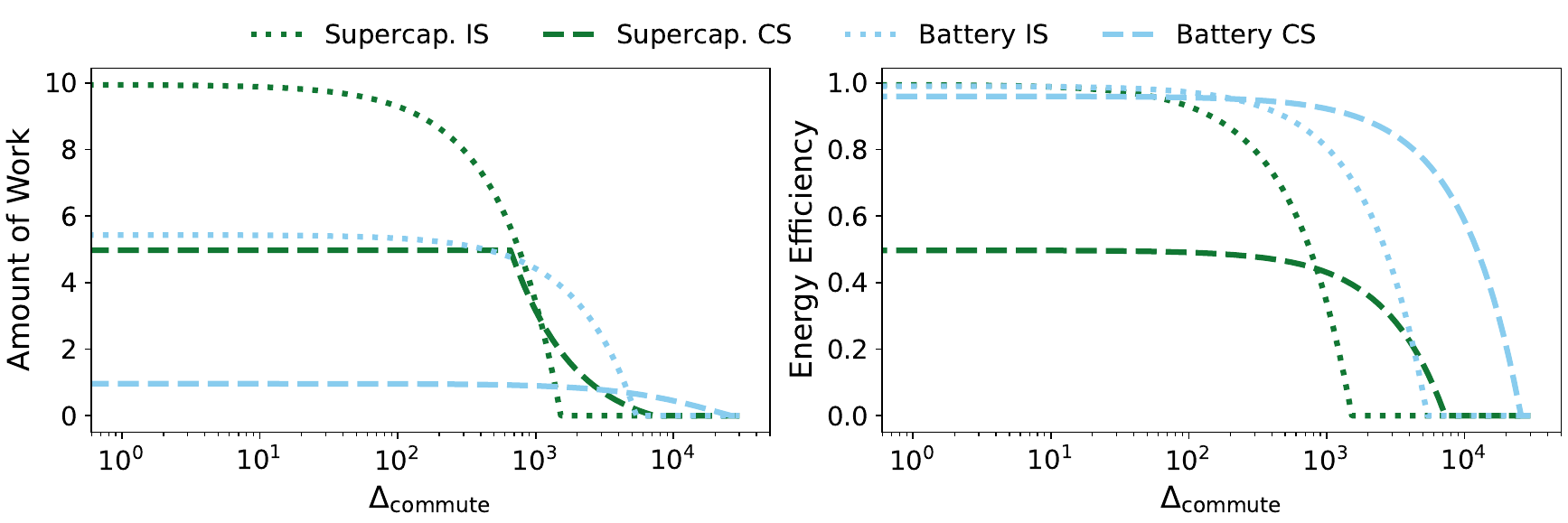}    
    \caption{Amount of work and energy efficiency of the different combinations of strategies and energy storages for $\tau = \zeta = 5$, $\eta = 1$ depending on the commuting time $\Delta_{\text{commute}}$.}
    \label{fig:combined_log_plot}
\end{figure}

This section demonstrates how swarm designers can use the proposed model to evaluate different configurations. We compare \indivstrat \space and \coopstrat \space across two energy storage technologies, supercapacitors and lithium-ion batteries, using the parameters from Section~\ref{sec:validation}. All four combinations of strategy and energy storage types are analyzed to illustrate how the model can be used to explore trade-offs and support design decisions.
To ensure a fair comparison, the overall system capacity $q_{\text{system}} = n^\text{w} q^\text{w}_{\text{max}} + n^\text{c} q^\text{c}_{\text{max}}$ is kept constant. Thus, a system using \coopstrat \space 
with parameters $\tau$ and $\zeta$ is compared to one using \indivstrat \space 
with $\tau+\zeta$ workers.

\begin{figure}[t]
    \centering
    \includegraphics[width=\linewidth]{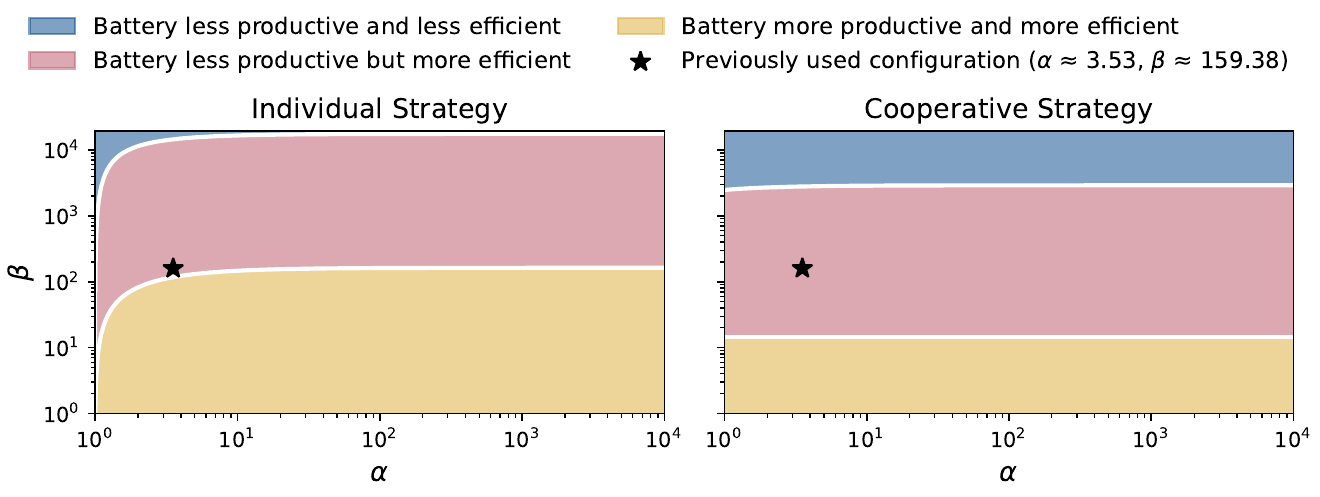}
    \caption{Evaluation of battery-based swarms with energy capacity $\alpha$ times higher and a charging rate $1/\beta$ of a supercapacitor-based swarm ($\tau=\zeta=5$, $\eta=1$, $\Delta_{\text{commute}}=700$). 
    Each colored region indicates whether a battery is more or less productive or efficient than a supercapacitor.
    The black star marks the previously used configuration in the analyses reported in Sections~\ref{sec:validation} and \ref{sec:results}.}
    \label{fig:bat_vs_supercap_alpha_beta}
\end{figure}

Fig.~\ref{fig:supercap_strat1_vs_strat2} shows the performance ratio of a supercapacitor system using \coopstrat\space compared to \indivstrat\space for $\Delta_{\text{commute}} \in \{1200, 1300, 1400\}$, $\eta \in \{0.5, 1, 2\}$, and $\tau, \zeta \in \{1, \dots, 10\}$.
A region can be seen where \coopstrat\space outperforms \indivstrat\space when approaching $\frac{\Delta_{\text{commute}}\nu_{\text{move}}}{q^\text{w}_{\text{max}}} \approx 40 \% $. This region is bounded by a lower limit, the minimum charger capacity needed to supply enough workers to surpass \indivstrat, and an upper limit, beyond which excess charger capacity favors \indivstrat, even though \coopstrat\space does not perform worse. It grows with larger $\Delta_{\text{commute}}$, and \coopstrat\space never outperforms \indivstrat\space if chargers have the same capacity as workers ($\tau = 1$). Similar trends were observed for battery-based systems. 

Fig.~\ref{fig:combined_log_plot} shows how work and energy efficiency vary with commuting time $\Delta_{\text{commute}}$ for different combinations of energy storage type and strategy, using $\tau = \zeta = 5$ and $\eta = 1$. 
For small $\Delta_{\text{commute}}$, \indivstrat\space outperforms \coopstrat\space in both metrics across all energy storage types. As $\Delta_{\text{commute}}$ increases, \coopstrat\space wins as the commute is more effective for a single mobile charger 
than
for $\zeta$ workers, 
even when accounting for transfer loss. Moreover, mobile chargers with a large capacity can commute longer distances, giving \coopstrat\space an advantage. 
When comparing energy storage types, supercapacitors achieve more work for shorter commutes due to faster charging, while batteries achieve higher energy efficiency due to larger capacity and lower transfer loss in \coopstrat.

Fig.~\ref{fig:bat_vs_supercap_alpha_beta} examines how variations in battery capacity and charging/transfer rates affect the performance relative to supercapacitors.
The swarm uses $q^\text{w}_{\text{bat,max}} = \alpha q^\text{w}_{\text{cap,max}}$ and $\nu_{\text{bat,charge}} = \nu_{\text{bat,transfer}} = 1/\beta \nu_{\text{cap,charge}} = 1/\beta \nu_{\text{cap,transfer}}$.
The black star marks the previously used configuration ($\alpha \approx 3.53$, $\beta \approx 159.38$) in the analyses reported in Sections~\ref{sec:validation} and \ref{sec:results}.
Results show that $\beta$ strongly influences performance, while $\alpha$ has little effect for $\alpha > 10$. For small $\beta$, batteries are more productive and efficient (yellow). As $\beta$ increases, they first become less productive (red) and then also less efficient (blue).
In no case are batteries more productive but less efficient. Finally, larger battery capacity reduces the required commuting frequency, which reduces the energy spent on traveling compared to supercapacitors.

\section{Conclusion}
\label{sec:conclusion}
This paper presents an analytical model for a cooperative energy-replenishment strategy for robot swarms.
Some members of the swarm perform work while others periodically provide them with energy.
The model aligns the activity cycles of swarm members and guarantees optimal throughput and energy efficiency.
Simulations conducted over a one-week period closely match the model's predictions, demonstrating its validity. 
A comparison with two numerical optimizers shows that they do not consistently achieve this optimal performance, sometimes fail to obtain a feasible solution, and incur orders-of-magnitude higher computational cost, highlighting the value of the analytical model.
The model is applied to predict performance across a range of operational scenarios and compared against a non-cooperative strategy.
Moreover, it is used to evaluate the impact of different energy storage types, illustrating support for informed system design decisions.

A limitation of the analytical model is the assumption of perfectly synchronized robots moving in unison, which may not hold in practical distributed systems. This motivates future work on more general models that allow workers to move to chargers and/or enable sequential energy transfer from charger to worker, as well as hybrid IS–CS strategies and validation on physical robotic platforms.

\begin{credits}
\subsubsection{\ackname} 
    This work was co-funded by EU Horizon Europe Framework Programme (“OpenSwarm”; grant 101093046); BMFTR (Robotics Institute Germany; grant 16ME1001); LOEWE center emergenCITY [LOEWE/1/12/519/03/05.001(0016)/72].
\subsubsection{\discintname}
%The authors have no competing interests to declare that are relevant to the content of this article. 
The authors declare no competing interests.
\end{credits}
\clearpage
%
% ---- Bibliography ----
%
% BibTeX users should specify bibliography style 'splncs04'.
% References will then be sorted and formatted in the correct style.
%
%\bibliographystyle{splncs04}
% \bibliography{mybibliography}
%
%\printbibliography
\bibliographystyle{splncs04}
\bibliography{bib}

\end{document}